\documentclass[letterpaper]{article}
\usepackage[preprint]{aaai2027}
\usepackage[hyphens]{url}
\usepackage{graphicx}
\usepackage{natbib}
\usepackage{caption}
\usepackage{algorithm}
\usepackage{algorithmic}
\usepackage{booktabs}
\usepackage{amsmath}
\usepackage{amssymb}
\usepackage{amsthm}
\usepackage{enumitem}

\usepackage{xcolor}

\newtheorem{theorem}{Theorem}
\newtheorem{lemma}{Lemma}
\newtheorem{corollary}{Corollary}

\newcommand{\Racer}{\textsc{Racer}}
\newcommand{\racerps}{\textsc{Racer}\text{-}\textsc{PS}}
\newcommand{\racergreedy}{\textsc{Racer}\text{-}\textsc{greedy}}
\newcommand{\racerucb}{\textsc{Racer}\text{-}\textsc{ucb}}

\newcommand{\hybridts}{\textsc{Racer-PS}}
\newcommand{\hybridgreedy}{\textsc{Racer-Greedy}}
\newcommand{\hybriducb}{\textsc{Racer-UCB}}

\newcommand{\vanilla}{\textsc{LLM-PSRL}}

\title{RACER: Role-Aligned Construction for Exploration Rules in LLM Agents}

\author{
    Haotian Xiang,
    Heng Zhang,
    Qin Lu\corresponding
}

\affiliations{
    University of Georgia\\
    Qin.Lu@uga.edu
}
\begin{document}

\maketitle

\begin{abstract}
Large language models (LLMs) have been adapted to sequential decision-making
through prompting, reflection, and in-context learning, yet these mechanisms do
not reliably produce the efficient \emph{exploration} that RL demands. A recent
algorithm-first approach implements Posterior Sampling for Reinforcement Learning
(PSRL) with LLMs, but by realizing all three of its steps (namely, posterior update, sampling, and planning) as free-form generation, it conflates subroutines with distinct computational demands: belief construction calls for semantic
interpretation, sampling for faithful randomization, and planning for reliable
optimization under a sampled hypothesis. To yield a better design, we introduce RACER (Role-Aligned Construction for Exploration Rules), an architecture in which the LLM constructs a machine-readable belief within a decision-compatible family, while classical routines consume that belief to produce an action or policy. Because the belief is
an explicit interface rather than free-form text, a single constructed belief
drives several exploration rules, so the choice of exploration strategy is decoupled from the language
model. A component-wise theorem separates the effects of belief construction,
sampling fidelity, and planning quality on downstream value, attributing each to
the single module that controls it. Across a Bernoulli bandit, stochastic
RiverSwim, and language-defined tasks, RACER matches classical exploration algorithms in conventional
settings, improves over fully verbalized PSRL and implicit-learning agents on
language tasks, and through ablations localizes the LLM's contribution to belief
construction.
\end{abstract}

\section{Introduction}

Large language models (LLMs) are increasingly deployed as agents that learn
through repeated interaction, with observations, actions, and feedback expressed
in natural language
\citep{yao2023react,shinn2023reflexion,monea2024icrl}.
However the interface is phrased, these agents still
confront the central obstacles of reinforcement learning (RL), and exploration is
the most consequential among them: an agent must decide which uncertainty to
resolve before it has gathered enough evidence to identify the best behavior
\citep{russo2018tutorial,jaksch2010near,osband2016deep,zhang2026kernel,zhang2026keda,xiang2026diffusion}.
Statistically efficient exploration is exactly what determines how quickly such an
agent can succeed, and it is precisely the capability that generic prompting,
reflection, and in-context adaptation do not reliably confer
\citep{krishnamurthy2024explore,nie2024evolve,klissarov2025modeling}.

\begin{figure*}[t]
    \centering
    \includegraphics[
        width=0.98\textwidth
    ]{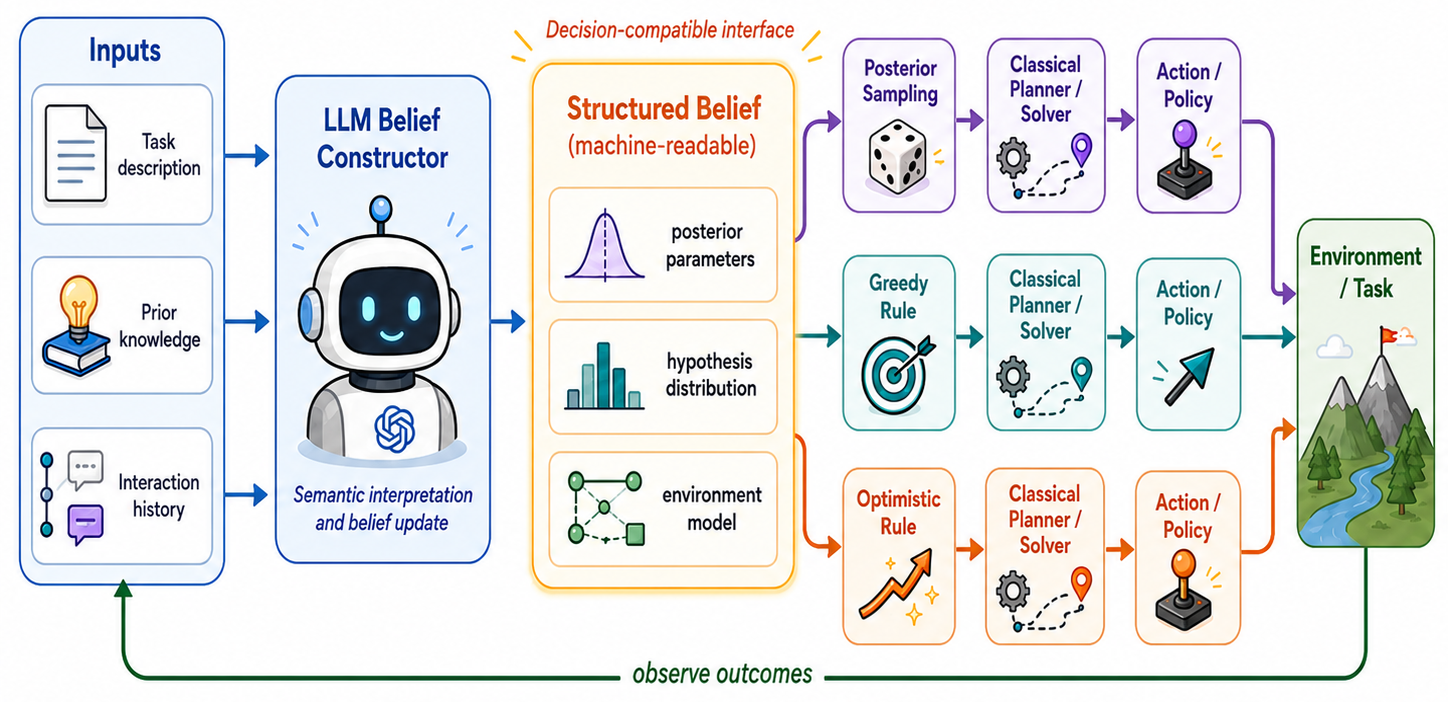}
    \caption{
RACER's role-aligned belief-to-decision pipeline.
The LLM combines the task description, its prior knowledge, and the interaction
history to construct and update a validated, machine-readable belief
$q_{\theta_k}$. This decision-compatible interface can be sampled for posterior
sampling, reduced to a point summary for greedy control, or converted into a
confidence object for optimistic control. Classical planners or solvers then
produce the corresponding action or policy, and observed outcomes are returned
to the belief constructor for the next update.
}
    \label{fig:method-overview}
\end{figure*}

Two lines of work bear on this problem. The first improves action selection through prompting, memory, and
in-context learning, but these mechanisms do not consistently produce efficient
exploration
\citep{yao2023react,shinn2023reflexion,monea2024icrl,krishnamurthy2024explore,nie2024evolve,klissarov2025modeling}.
The second takes an algorithm-first view: rather than asking an LLM to
\emph{infer} an exploration strategy, \citet{arumugam2026llmpsrl} explicitly
\emph{implement} Posterior Sampling for RL (PSRL)
\citep{strens2000bayesian,osband2013more}, maintaining a textual posterior,
verbalizing one plausible environment, and acting optimally for it, thus bringing a
provably efficient algorithm to language tasks that resist tabular modeling, and
outperforming agents that rely on implicit adaptation. This establishes that
algorithmic structure should be \emph{supplied} rather than rediscovered, but it
leaves open how that structure should be implemented. An RL algorithm is an
ordered sequence of computations whose steps need not share a substrate: PSRL
first \emph{constructs} a belief from prior knowledge and observations, then
\emph{samples} a plausible hypothesis, and finally \emph{plans} the decision that
hypothesis induces
\citep{strens2000bayesian,osband2013more,russo2018tutorial}.
Only the first genuinely needs semantic interpretation;
sampling requires that realized hypotheses preserve the belief's uncertainty, and
planning requires optimizing actions under a fixed hypothesis---both exact
operations for which classical routines exist. Implementing all three as free-form
generation makes the pipeline uniform but does not preserve these distinct
semantics, and because each subroutine feeds the next, the errors compound: a
verbal sampler that collapses uncertainty toward typical hypotheses starves
exploration, and a free-form actor that misplans squanders even a faithful sample
\citep{gu2025dice,zhao2026dice,zhang2025verbalized,valmeekam2023planning,kambhampati2024modulo}.
The design question is therefore not whether to use an LLM or a classical
algorithm, but \emph{where to place the interface} between semantic inference and
statistical decision-making.
We place that interface at a structured belief and build \Racer{} (Role-Aligned
Construction for Exploration Rules) around it, illustrated in Figure~
\ref{fig:method-overview}. For each task, the agent designer
specifies a decision-compatible belief family whose parameters can be validated,
sampled, summarized, and handed to a solver; the LLM's sole role is to map the
task description and interaction history into this family, after which sampling and
planning are performed by routines with explicit computational semantics. The
primary agent retains the PSRL decision rule, while greedy and optimistic variants
consume the \emph{same} belief, showing that one constructed belief can support
different exploration objectives. This role assignment yields a direct theoretical
handle: at a fixed history, downstream value can drift from a reference pipeline
only through the constructed belief, the realized sample, or the implemented
planner, and our bound separates these three terms without assuming the LLM
reproduces any classical posterior. We evaluate \Racer{} across canonical bandits,
stochastic tabular control, and language-defined decision problems, with ablations
that retain sampling or planning inside the LLM to localize the contribution of
each assigned role.

\paragraph{Contributions.}
\begin{itemize}
    \item We identify a \emph{subroutine-assignment} problem in algorithm-first
      LLM agents: choosing a sound exploration algorithm is not enough when its
      belief, sampling, and planning steps are all realized by a single free-form
      mechanism.
    \item We formulate a \emph{structured belief} as a decision-compatible
      interface between language understanding and classical exploration---the LLM
      constructs and updates it, while explicit routines sample and plan from it.
    \item We prove a component-wise belief-to-decision bound that separates belief
      construction error, sampling fidelity error, and planning error, and derive a
      Bayesian regret corollary for MDP-space posterior sampling with an
      optimal-policy selector.
    \item We evaluate \Racer{} across canonical bandits, stochastic tabular
      control, and language-defined decision problems, using ablations to localize
      the contribution of each role.
\end{itemize}

\paragraph{Related work.}
LLM-Modulo, LLM+P, PAL, and Program of Thoughts externalize computation to
external procedures
\citep{kambhampati2024modulo,liu2023llmp,gao2023pal,chen2023pot}, and
WorldCoder and Code World Models build executable world models for external
planners \citep{tang2024worldcoder,lehrach2026cwm}. Other methods elicit a
one-time prior \citep{capstick2025autoelicit,zhu2024eliciting} or couple LLMs
with confidence indices or Thompson-style mechanisms
\citep{nie2024evolve,menet2026tosfit,xiang2025adapting,xiang2025vbll,xiang2026mobo}. \Racer{} instead maintains an online
probabilistic belief that posterior-sampling, greedy, and optimistic rules share,
with a role-specific error decomposition.

\section{Problem Formulation and Preliminaries}\label{sec:prelim}

Consider a finite-horizon, episodic Markov decision process (MDP)
$\mathcal{M}:=\langle \mathcal{S},\mathcal{A},\mathcal{R},\mathcal{T},\rho,H\rangle${~\citep{puterman1994markov}},
where $\mathcal{S}$ and $\mathcal{A}$ denote the state and action spaces,
$\mathcal{R}\colon\mathcal{S}\times\mathcal{A}\to[0,1]$ is a bounded mean-reward
function, $\mathcal{T}\colon\mathcal{S}\times\mathcal{A}\to\Delta(\mathcal{S})$
is the transition kernel, $\rho\in\Delta(\mathcal{S})$ is the initial-state
distribution, and $H\in\mathbb{N}$ is the horizon. The agent interacts with
$\mathcal{M}$ over $K$ episodes: in episode $k$, an initial state is drawn as
$s_1\sim\rho(\cdot)$ and, at each step $h\in[H]$, the agent observes
$s_h\in\mathcal{S}$, selects $a_h\in\mathcal{A}$, receives a reward
$r_h\in[0,1]$ with mean $\mathcal{R}(s_h,a_h)$, and transitions to
$s_{h+1}\sim\mathcal{T}(\cdot\mid s_h,a_h)$. Behavior is encoded by a
non-stationary policy $\pi\colon\mathcal{S}\times[H]\to\Delta(\mathcal{A})$,
whose value functions are given by
\begin{align}
  Q^{\pi}_{\mathcal{M},h}(s,a)
 & =\mathbb{E}\!\left[\sum_{h'=h}^{H}\mathcal{R}(s_{h'},a_{h'})
  \;\middle|\; s_h=s,\,a_h=a\right] \nonumber\\
  V^{\pi}_{\mathcal{M},h}(s)
  &=\mathbb{E}_{a\sim\pi_h(\cdot\mid s)}\!\left[Q^{\pi}_{\mathcal{M},h}(s,a)\right],
  \label{eq:value}
\end{align}
and an optimal policy $\pi^{\star}$ attains the supremal value
$V^{\star}_{\mathcal{M},h}(s)=\sup_{\pi\in\Pi}V^{\pi}_{\mathcal{M},h}(s)$
for all $s\in\mathcal{S}$ and $h\in[H]$, where $\Pi$ denotes the class of all
non-stationary, stochastic policies. We write
$\tau_k=\bigl(s^{(k)}_1,a^{(k)}_1,r^{(k)}_1,\dots,
s^{(k)}_H,a^{(k)}_H,r^{(k)}_H,s^{(k)}_{H+1}\bigr)$
for the trajectory realized in episode $k$ and
$\mathcal{H}_k=\{\tau_1,\dots,\tau_{k-1}\}$ for the history available at its
outset, so that a learning algorithm is a sequence of policies
$\{\pi^{(k)}\}_{k\in[K]}$ with $\pi^{(k)}$ measurable with respect to
$\mathcal{H}_k$. Performance is measured by the cumulative Bayesian regret
\begin{align}
  \mathrm{BR}(K)
  :=
  \mathbb{E}\!\left[
  \sum_{k=1}^{K}
  \Bigl(
  J_{\mathcal{M}^{\star}}^{\star}
  -
  J_{\mathcal{M}^{\star}}(\pi^{(k)})
  \Bigr)
  \right],
  \label{eq:BR}
\end{align}
where the expectation is taken over the prior uncertainty in
$\mathcal{M}$, the interaction trajectories, and the algorithmic
randomness. Sublinear growth of \eqref{eq:BR} implies that the average
expected per-episode suboptimality converges to zero.

\subsection{Exploration in Model-Based RL (MBRL)}
Towards sample efficiency, MBRL builds a belief for the MDP ${\cal M}$ from the interaction history ${\cal H}_k$, given by   $\mathbb{P}(\mathcal{M}\mid\mathcal{H}_k)$, based on which policy search is executed. It is convenient
to write the expected return of a policy $\pi$ in a candidate MDP
$\tilde{\mathcal{M}}$ as
$J_{\tilde{\mathcal{M}}}(\pi)
=\mathbb{E}_{s_1\sim\beta}\!\bigl[V^{\pi}_{\tilde{\mathcal{M}},1}(s_1)\bigr]$,
so that $\pi^{\star}=\arg\max_{\pi\in\Pi}J_{\mathcal{M}}(\pi)$ is optimal for the
true dynamics. Exploration strategies differ in how they turn the residual
uncertainty encoded in $\mathbb{P}(\mathcal{M}\mid\mathcal{H}_k)$ into the policy
$\pi^{(k)}$ deployed at episode $k$.

\emph{Greedy exploitation} maximizes expected return under the current beliefs,
marginalizing over both aleatoric and epistemic uncertainty,
\begin{equation}
  \pi^{(k)}_{\mathrm{greedy}}
  =\arg\max_{\pi\in\Pi}\;
  \mathbb{E}_{\mathcal{M}\sim\mathbb{P}(\cdot\mid\mathcal{H}_k)}
  \bigl[J_{\mathcal{M}}(\pi)\bigr].
  \label{eq:greedy}
\end{equation}
This choice admits efficient solvers and is the most common in practice, but by
averaging epistemic uncertainty away as though it were noise, it explores
insufficiently; it is provably efficient only in restricted regimes such as
linear-quadratic control and otherwise stalls in local optima.

\emph{Thompson (posterior) sampling} (TS or PS) instead draws a single MDP $\mathcal{M}^{(k)}$ from the posterior at the start of each episode and acts optimally within it. This is implemented as
\begin{equation}
  \tilde{\mathcal{M}}^{(k)}\sim\mathbb{P}(\mathcal{M}\mid\mathcal{H}_k),
  \quad
  \pi^{(k)}_{\mathrm{TS}}
  =\arg\max_{\pi\in\Pi}\;J_{\tilde{\mathcal{M}}^{(k)}}(\pi)
  \label{eq:ts}
\end{equation}
Here, the problem reduces to the same
optimization solved in~\eqref{eq:greedy} for a single model; it is theoretically
grounded but presumes that the posterior can be sampled tractably, which fails
for many expressive model classes.

Alternatively, \emph{upper-confidence RL} (UCRL) follows the optimism-in-the-face-of-uncertainty principle,
optimizing jointly over policies and the set $\mathcal{C}_k$ of all
statistically plausible MDPs consistent with $\mathcal{H}_k$, namely
\begin{equation}
  \pi^{(k)}_{\mathrm{UCRL}}
  =\arg\max_{\pi\in\Pi}\;\max_{\tilde{\mathcal{M}}\in\mathcal{C}_k}\;
  J_{\tilde{\mathcal{M}}}(\pi).
  \label{eq:ucrl}
\end{equation}
In the continuous-dynamics variant, $\mathcal{C}_k$ is the confidence region of
the calibrated model~\citep{xiang2026polar}, i.e., the MDPs whose dynamics $\tilde{f}$ satisfy
$\lvert \tilde{f}(s,a)-\boldsymbol{\mu}_{k-1}(s,a)\rvert
\le \beta_{k-1}\,\boldsymbol{\sigma}_{k-1}(s,a)$
elementwise for all $(s,a)\in\mathcal{S}\times\mathcal{A}$. Optimism yields strong exploration guarantees,
but the joint maximization over $\pi$ and $\tilde{\mathcal{M}}$ is in general
intractable, and the solvers developed for greedy exploitation~\eqref{eq:greedy}
do not apply to it directly.

\subsection{LLM Implementation of PSRL }
Classical MBRL is powerful but confined to domains where the MDP admits an
explicit statistical model, leaving the natural-language tasks on which LLMs
excel out of its reach. To bridge this gap, attempts have been made to implement
PSRL with LLMs rather than replacing it with a bespoke
LLM agent in \citep{arumugam2026llmpsrl}, where each of the three atomic subroutines of the PSRL is realized
by a separate LLM: an \emph{approximate posterior updater} that reconciles the
prior belief with the observed trajectory $\tau_k$, a \emph{posterior sampler}
that emits a single plausible hypothesis about the environment's transitions and
rewards, and an \emph{optimal-policy} model that acts with respect to that
hypothesis. The ``posterior'' here is a textual summary of what is known and what
remains uncertain about $\mathcal{M}$, so that natural language serves as the
epistemic state in place of an explicit statistical object such as a Dirichlet or
Beta distribution. While this design retains the strategic exploration of
TS~\eqref{eq:ts} in language-based tasks inaccessible to classical
PSRL, it also exposes two weaknesses that trace directly to the two operations
\eqref{eq:ts} demands. The first is in \emph{posterior sampling}: the LLM must
both maintain a faithful belief over $\mathcal{M}$ and draw a genuine sample from
it, yet the language proxy concentrates slowly and imperfectly, leaving
non-negligible mass on transitions and rewards that do not exist, and the
fidelity of this approximate posterior degrades as the state--action space grows.
The second is in \emph{planning}: even given a high-fidelity sample
$\mathcal{M}^{(k)}$, computing $\pi^{\star}_{\mathcal{M}^{(k)}}$ requires solving
the induced planning problem, and the optimal-policy LLM struggles to select
value-maximizing actions under stochastic dynamics or over longer horizons,
defaulting to myopic choices rather than reasoning about the value of downstream
 states.

\section{Method: Role-Aligned Belief Construction}

The LLM implementation of PSRL~\cite{arumugam2026llmpsrl} falters because
free-form generation is used to maintain the belief, sample
from it, and plan against the draw. Yet only the first of these actually
needs a language model; sampling and planning are classical operations for which
exact, well-understood routines already exist. To bridge this gap, we propose a framework \textbf{RACER}
that relies on the LLM to {\bf R}ole-{\bf A}ligned belief {\bf C}onstruction for classical {\bf E}xploration
{\bf R}ules. Specifically, \textsc{RACER} confines the LLM to constructing an explicit
belief and delegates sampling, summarization, and confidence-set construction to
classical routines, so that a single constructed belief supports posterior
sampling, certainty-equivalent greedy control, and optimistic control. We refer to the three
resulting agents as \racerps{} (posterior sampling), \racergreedy{} (certainty-equivalent greedy), and
\racerucb{} (optimistic).

\subsection{Task-Specific Belief Families}
\label{sec:belief-families}

The quantity that must be inferred for decision-making need not be a full MDP.
Let $z\in\mathcal{Z}_d$ denote a task-specific hypothesis that is
\emph{sufficient} for control: each $z$ fixes a candidate MDP
$\tilde{\mathcal{M}}(z)$, and hence an objective
\begin{equation}
  J(z,\pi):=J_{\tilde{\mathcal{M}}(z)}(\pi)
  =\mathbb{E}_{s_1\sim\rho}\!\bigl[V^{\pi}_{\tilde{\mathcal{M}}(z),1}(s_1)\bigr],
  \label{eq:hyp-objective}
\end{equation}
against which a solver can plan. The hypothesis space $\mathcal{Z}_d$ is chosen
to expose only what the downstream decision requires: in a bandit, $z$ collects
the per-arm reward parameters; in a tabular task, the transition and reward
tables; in a language-defined environment, an environment proxy such as a hidden
code, a target word, or a diagnosis. A belief over $\mathcal{M}$ in
\eqref{eq:greedy}--\eqref{eq:ucrl} then specializes to a belief over $z$, with
$z=\mathcal{M}$ recovering the full posterior
$\mathbb{P}(\mathcal{M}\mid\mathcal{H}_k)$ as a special case.

For a task described by $d$, the agent designer specifies a belief family
\begin{equation}
  \mathcal{Q}_d=\{q_\theta:\theta\in\Theta_d\}\subseteq\Delta(\mathcal{Z}_d),
  \label{eq:belief-family}
\end{equation}
parameterized by a machine-readable $\theta$. The belief family is task-specific. Conjugate bandit and tabular models use standard
parametric distributions (e.g., Beta or Dirichlet), for which all four operations
are textbook. Finite language tasks place a distribution over an explicit
candidate set, or over constraints that induce one. Open-ended tasks, whose
candidate hypotheses are proposed by the LLM, use a compact structured support
whose contents and weights are revised as evidence accrues, subject to the
schema; the support need not enumerate every semantically possible explanation,
only carry enough mass to guide exploration.
In every case the belief is an explicit object with fixed semantics, in contrast
to the free-form textual ``posterior'' of the verbalized implementation.

To serve as the shared interface
between the LLM and the exploration rules, $\theta$ must support four
operations:
\begin{enumerate}[label=(\roman*),leftmargin=*,itemsep=2pt]
  \item \textbf{validate} whether $\theta\in\Theta_d$, so that only well-formed
    beliefs are consumed;
  \item \textbf{sample} $z\sim q_\theta$, as required by posterior
    sampling~\eqref{eq:ts};
  \item \textbf{reduce} $q_\theta$ to the point summary or confidence object
demanded by the selected rule---a summary for certainty-equivalent
greedy control, or a plausible set for optimism~\eqref{eq:ucrl};
  \item \textbf{realize} a hypothesis $z\in\mathcal{Z}_d$ as the concrete input
    a task solver expects.
\end{enumerate}
These requirements make the representation \emph{decision-compatible} rather than
merely parseable: the same $\theta$ can be sampled, summarized, or inflated into
a confidence set, so a single belief drives any of the exploration strategies of
Section~\ref{sec:prelim} without change.

\subsection{LLM Belief Construction and Update}
\label{sec:belief-construction}

After fixing the belief family, the LLM then decides which
member of it the evidence supports. Specifically, at the start of the interaction, the LLM
receives the task description $d$ together with the schema of $\Theta_d$ and
constructs an initial parameter
\begin{equation}
  \theta_0=\operatorname{Construct}_{\mathrm{LLM}}(d,\Theta_d),
  \label{eq:initial-construction}
\end{equation}
which encodes whatever prior knowledge the model brings to the task (e.g., plausible
failure modes for a customer issue, letter frequencies for a word game) as an
explicit distribution rather than as latent text. After episode $k$, it revises
the belief from the previous parameter $\theta_{k-1}$ and the newly observed trajectory $\tau_k$,
\begin{equation}
  \theta_k=\operatorname{Update}_{\mathrm{LLM}}(d,\theta_{k-1},\tau_k,\Theta_d),
  \label{eq:online-construction}
\end{equation}
so that $\theta_{k-1}$ is a recursive belief state for the history $\mathcal{H}_k$
available before episode $k$, in the same role the posterior
$\mathbb{P}(\mathcal{M}\mid\mathcal{H}_k)$ plays in
\eqref{eq:greedy}--\eqref{eq:ucrl}. The constructor is free to use task semantics
and world knowledge when interpreting $\tau_k$, but its output is confined to the
schema: a validator applies operation~(i) of §\ref{sec:belief-families}, checking
required fields, support, parameter ranges, normalization, and any task-specific
consistency conditions, and only beliefs that pass are consumed downstream.
Rejections trigger a fixed retry-or-fallback rule held constant within each
experimental configuration, so that the interface between the LLM and the solvers
is deterministic even though the constructor is not.

Equations~\eqref{eq:initial-construction} and \eqref{eq:online-construction} are
the \emph{only} place free-form reasoning enters the pipeline. The LLM decides how
linguistic evidence should move the epistemic state; it does not draw the random
sample that realizes the resulting uncertainty, and it does not compute the policy
that consumes the draw. This is precisely the responsibility that the verbalized
implementation of Section~\ref{sec:prelim} could not discharge reliably: a belief
that lives in text concentrates slowly and leaks mass onto nonexistent outcomes,
whereas $q_{\theta_k}$ is a genuine distribution whose concentration is governed by
the update rule.

\subsection{Classical Sampling and Solver-Based Control}
\label{sec:control}

Given a validated belief $q_{\theta_{k-1}}$, the exploration rule is applied by
classical routines. For the TS agent, an external
pseudo-random variable $\xi_k\sim\operatorname{Unif}(0,1)$ drives the sampler of
operation~(ii),
\begin{equation}
  z_k=\operatorname{Sample}(q_{\theta_{k-1}},\xi_k),
  \label{eq:classical-sample}
\end{equation}
implemented by a standard routine for the chosen family, so the law of $z_k$ is
$q_{\theta_{k-1}}$ up to numerical precision, not an approximation whose bias
depends on a prompt. A solver then returns the policy optimal for the sampled
hypothesis via operation~(iv),
\begin{equation}
  \pi^{(k)}=\operatorname{Solve}(z_k)\in\arg\max_{\pi\in\Pi}J(z_k,\pi),
  \label{eq:classical-solve}
\end{equation}
with $z_k$ fixed for the episode as in PSRL. Together
\eqref{eq:classical-sample}--\eqref{eq:classical-solve} instantiate PS~\eqref{eq:ts} with $q_{\theta_{k-1}}$ in place of
$\mathbb{P}(\mathcal{M}\mid\mathcal{H}_k)$; because the draw is exact and the plan
comes from a task solver rather than a language model, both the sampling and the
planning bottleneck of Section~\ref{sec:prelim} are removed at once.

The same belief supports the other two exploration strategies without any change
to the constructor. \hybridgreedy{} replaces the sample \eqref{eq:classical-sample}
with the point summary of operation~(iii),
$\bar z_k=\operatorname{Summary}(q_{\theta_{k-1}})$, and solves for
$\bar z_k$, thereby defining a certainty-equivalent greedy policy.
This policy coincides with \eqref{eq:greedy} whenever
\[
J(\bar z_k,\pi)
=
\mathbb{E}_{z\sim q_{\theta_{k-1}}}
[J(z,\pi)]
\qquad
\text{for every }\pi\in\Pi.
\] \hybriducb{}
instead inflates the belief into the confidence object
$\mathcal{C}_k=\mathcal{C}(q_{\theta_{k-1}})$ and applies an optimistic solver
$\arg\max_{\pi}\max_{z\in\mathcal{C}_k}J(z,\pi)$, following the optimism
principle of UCRL~\eqref{eq:ucrl}. The three agents therefore hold the belief constructor
\eqref{eq:online-construction} fixed and differ in how uncertainty is turned into a
policy, which lets us attribute any performance gap to the
exploration principle rather than to the quality of belief construction.
Algorithm~\ref{alg:raco} summarizes the shared pipeline.

\begin{algorithm}[t]
\caption{RACER}
\label{alg:raco}
\begin{algorithmic}[1]
\REQUIRE task description $d$, belief family $\mathcal{Q}_d$ with schema
  $\Theta_d$, solver $\operatorname{Solve}$, exploration rule
  $\mathrm{rule}\in\{\textsc{ps},\textsc{greedy},\textsc{ucb}\}$
\STATE $\theta_0\leftarrow\operatorname{Construct}_{\mathrm{LLM}}(d,\Theta_d)$;
  \; validate $\theta_0\in\Theta_d$
\FOR{$k=1,2,\dots,K$}
  \STATE \textbf{consume belief per rule:}
   \STATE \quad\ \  \textsc{ps}: \; $z_k\leftarrow\operatorname{Sample}(q_{\theta_{k-1}},\xi_k)$,
    \; $\xi_k\sim\operatorname{Unif}(0,1)$
 \STATE \quad \ \ \textsc{greedy}: \; $z_k\leftarrow\operatorname{Summary}(q_{\theta_{k-1}})$
  \STATE \quad\ \  \textsc{ucb}: \; $\mathcal{C}_k\leftarrow\mathcal{C}(q_{\theta_{k-1}})$
 \STATE $\pi^{(k)}\leftarrow
    \begin{cases}
      \operatorname{Solve}(z_k) & \text{\textsc{ps}, \textsc{greedy}}\\
      \arg\max_{\pi}\max_{z\in\mathcal{C}_k}J(z,\pi) & \text{\textsc{ucb}}
    \end{cases}$
\STATE roll out $\pi^{(k)}$ for $H$ steps, observe trajectory $\tau_k$
 \STATE $\theta_k\leftarrow
    \operatorname{Update}_{\mathrm{LLM}}(d,\theta_{k-1},\tau_k,\Theta_d)$;
    \; validate, else apply fallback
\ENDFOR
\end{algorithmic}

\end{algorithm}

\section{Theoretical Guarantees}
\label{sec:theory}

\Racer{} separates belief construction, sampling, and planning into
three explicit roles. We first bound their effects at a fixed history and
then bound the Bayesian regret of \racerps{} in terms of belief fidelity,
posterior disagreement, and planner error. Complete proofs and a detailed discussion of the assumptions, scope, and
convergence implications are provided in Appendix~\ref{app:theory}.

\subsection{Interface-Level Decomposition}

\begin{theorem}[Role-aligned belief-to-decision decomposition]
\label{thm:decomposition}
Fix the episode-start information
$(d,\mathcal{H}_k,\theta_{k-1})$ and a true environment
$\mathcal{M}^{\star}$. Assume per-step rewards lie in $[0,1]$, so episode
returns lie in $[0,H]$. Let $p_k$ be a reference distribution on
$\mathcal{Z}$, let $q_k:=q_{\theta_{k-1}}$ be the belief used in episode
$k$, and let $\widetilde q_k$ be the sampling law produced by the sampler.
Let $\Gamma,\widehat\Gamma\colon\mathcal{Z}\to\Pi$ be measurable policy
maps. For $z\in\mathcal{Z}$, define
\begin{equation}
G_k(z):=J_{\mathcal{M}^{\star}}(\Gamma(z)),
\qquad
\widehat G_k(z):=
J_{\mathcal{M}^{\star}}(\widehat\Gamma(z)).
\end{equation}
If, for a deterministic constant
$\epsilon_k^{\mathrm{plan}}\geq0$,
\begin{equation}
\sup_{z\in\mathcal{Z}}
\left|G_k(z)-\widehat G_k(z)\right|
\leq \epsilon_k^{\mathrm{plan}},
\label{eq:planner-error}
\end{equation}
then
\begin{align}
&\left|
\mathbb{E}_{p_k}[G_k]
-
\mathbb{E}_{\widetilde q_k}[\widehat G_k]
\right|
\nonumber\\
&\quad\leq
H\operatorname{TV}(p_k,q_k)
+H\operatorname{TV}(q_k,\widetilde q_k)
+\epsilon_k^{\mathrm{plan}},
\label{eq:decomposition}
\end{align}
\end{theorem}
where
\[
\operatorname{TV}(p,q)
:=
\sup_{A\in\mathcal{B}}|p(A)-q(A)|
=
\frac{1}{2}\|p-q\|_1
\]
whenever densities exist.
The three terms in Equation~\eqref{eq:decomposition} correspond to belief,
sampling, and planning error. For \racerps{}, exact sampling gives
$\widetilde q_k=q_k$. If $\Gamma$ and $\widehat\Gamma$ are the same deterministic planner
with the same tie-breaking rule, the planning term also vanishes.
Because $\Gamma$ and $\widehat\Gamma$ are measurable policy maps,
Theorem~\ref{thm:decomposition} directly covers the information-gain,
constrained-word, and rule-based solvers used in the language-defined tasks,
without requiring episodic-return maximization.

\begin{table*}[t]
\centering
\scriptsize
\setlength{\tabcolsep}{3.0pt}
\caption{
Main results across three evaluation regimes.
Panel A tests the TS specialization of PSRL;
Panel B tests classical PSRL in a stochastic tabular MDP;
and Panel C tests exploration when the belief must be constructed
over language-defined hypotheses.
Entries are mean $\pm$ standard deviation.
Complete baselines, conditions, and secondary metrics are reported in
Tables~\ref{tab:group_c}, \ref{tab:group_a}, and \ref{tab:group_b} in Appendix~\ref{app:additional experiments}.
}
\label{tab:main_results}
\begin{tabular}{lcccccc}
\toprule
& \multicolumn{1}{c}{\textbf{A: Bandit}}
& \multicolumn{1}{c}{\textbf{B: Classical PSRL}}
& \multicolumn{4}{c}{\textbf{C: Language-Defined Beliefs}} \\
\cmidrule(lr){2-2}
\cmidrule(lr){3-3}
\cmidrule(lr){4-7}
Method
& Bern.\ $T{=}1000$ $\downarrow$
& RiverSwim (well) $\downarrow$
& Wordle $\uparrow$
& Comb.\ Lock $\uparrow$
& 20Q $\uparrow$
& CSB $\downarrow$ \\
\midrule
Classical TS/PSRL
& $\mathbf{34.91 \pm 18.49}$
& $13.03 \pm 13.35$
& -- & -- & -- & -- \\

ICPI
& $43.62 \pm 30.25$
& $47.99 \pm 1.85$
& $8.0 \pm 0.0$
& $23.3 \pm 1.5$
& $15.3 \pm 0.6$
& $18.83 \pm 9.75$ \\

ICRL
& $85.57 \pm 58.68$
& $30.21 \pm 16.69$
& $4.3 \pm 1.2$
& $20.0 \pm 2.0$
& $0.7 \pm 0.5$
& $12.10 \pm 9.34$ \\

Reflexion
& $70.97 \pm 82.65$
& $24.40 \pm 21.32$
& $3.7 \pm 0.6$
& $8.3 \pm 0.6$
& $0.3 \pm 0.6$
& $14.27 \pm 9.28$ \\

\vanilla
& $46.86 \pm 74.12$
& $15.89 \pm 8.15$
& $17.7 \pm 0.6$
& $36.7 \pm 1.5$
& $19.0 \pm 2.0$
& $20.77 \pm 5.25$ \\
\midrule

\hybridts
& $\mathbf{34.92 \pm 18.26}$
& $9.51 \pm 11.70$
& $\mathbf{22.0 \pm 3.6}$
& $\mathbf{40.0 \pm 0.0}$
& $\mathbf{37.0 \pm 0.0}$
& $16.56 \pm 5.44$ \\

\hybriducb
& $37.79 \pm 14.61$
& $\mathbf{5.23 \pm 9.08}$
& $19.3 \pm 2.1$
& $37.0 \pm 1.0$
& $33.3 \pm 1.2$
& $13.08 \pm 6.23$ \\

\hybridgreedy
& $92.06 \pm 98.94$
& $5.28 \pm 10.96$
& $19.0 \pm 1.0$
& $37.0 \pm 1.0$
& $34.0 \pm 1.7$
& $\mathbf{9.37 \pm 9.52}$ \\
\bottomrule
\end{tabular}
\vspace{-4mm}
\end{table*}

\subsection{Bayesian Regret}

Now let the hypothesis space be the MDP space and set
\[
p_k
:=
\mathbb{P}\!\left(
\mathcal{M}^{\star}\in\cdot
\mid
d,\mathcal{H}_k,\theta_{k-1}
\right).
\] Let
$\mathcal{M}^{(k)}\sim p_k$ be a fresh posterior sample. For this subsection, let $\Gamma$ be a measurable optimal-policy
selector, so that
$J_{\mathcal{M}}(\Gamma(\mathcal{M}))=J_{\mathcal{M}}^{\star}$
for every candidate MDP $\mathcal{M}$. Define
\begin{align}
\delta_k^{\mathrm{ps}}
&:=
\mathbb{E}\Bigl[
\bigl|
J_{\mathcal{M}^{(k)}}
  (\Gamma(\mathcal{M}^{(k)}))-
J_{\mathcal{M}^{\star}}
  (\Gamma(\mathcal{M}^{(k)}))
\bigr|
\nonumber\\
&\qquad\quad
\Bigm|
d,\mathcal{H}_k,\theta_{k-1}
\Bigr].
\label{eq:posterior-disagreement}
\end{align}
This quantity measures posterior value disagreement on the policy selected
from the posterior sample.

\begin{corollary}[Regret under approximate belief construction]
\label{cor:regret}
Consider \textnormal{\racerps{}} with an exact sampler and a planner for
which Equation~\eqref{eq:planner-error} holds almost surely with the
deterministic bound $\epsilon_k^{\mathrm{plan}}$. Suppose
\begin{equation}
\mathbb{E}\!\left[
\operatorname{TV}
\left(
q_{\theta_{k-1}},p_k
\right)
\right]
\leq
\varepsilon_k^{\mathrm{bel}}.
\label{eq:belief-fidelity}
\end{equation}
Then
\begin{equation}
\mathrm{BR}(K)
\leq
\sum_{k=1}^{K}\mathbb{E}[\delta_k^{\mathrm{ps}}]
+
H\sum_{k=1}^{K}\varepsilon_k^{\mathrm{bel}}
+
\sum_{k=1}^{K}\epsilon_k^{\mathrm{plan}}.
\label{eq:regret-decomp}
\end{equation}
\end{corollary}
Equation~\eqref{eq:regret-decomp} separates posterior uncertainty, belief
approximation, and planning error along the history generated by
\racerps{}.

\paragraph{Convergence.}
Because $0\leq\delta_k^{\mathrm{ps}}\leq H$, vanishing per-episode terms,
\begin{equation}
\mathbb{E}[\delta_k^{\mathrm{ps}}]\to0,
\qquad
\varepsilon_k^{\mathrm{bel}}\to0,
\qquad
\epsilon_k^{\mathrm{plan}}\to0,
\end{equation}
imply $\mathrm{BR}(K)=o(K)$ by Ces\`aro convergence. If all three terms are
$O(k^{-1/2})$, then $\mathrm{BR}(K)=O(\sqrt{K})$ for fixed $H$.
Decay of $\delta_k^{\mathrm{ps}}$ is expected when posterior models become
value-consistent on posterior-sampled policies, as in identifiable finite or
regular parametric models under informative interaction. In structured
settings, its rate depends on how quickly observations resolve
policy-relevant uncertainty.

\begin{table}[t]
\centering
\small
\setlength{\tabcolsep}{4pt}
\caption{Ablating the LLM's role in belief construction. On Bernoulli the elicited prior explains most of the gain; on RiverSwim the LLM update contributes more. }
\label{tab:belief}
\begin{tabular}{lccrr}
\toprule
Method & Prior & Upd.\ & Bern\,($T{=}100$)\,$\downarrow$ & RiverSwim\,$\downarrow$ \\
\midrule
\textsc{Classical} & Unif & Exact & $9.62_{\pm 3.36}$ & $14.12_{\pm 10.97}$ \\
\textsc{Inf}-TS    & LLM  & Exact & $4.25_{\pm 1.90}$ & $13.03_{\pm 13.35}$ \\
\hybridts          & LLM  & LLM   & $\mathbf{3.33_{\pm 1.78}}$ & $\mathbf{\phantom{0}9.51_{\pm 11.70}}$ \\
\bottomrule
\end{tabular}
\end{table}

\begin{table}[t]
\centering
\small
\caption{20Q sampler/planner ablation}
\label{tab:20q_2x2}
\begin{tabular}{lccc}
\toprule
Method & Sampling & Planning & Solved $\uparrow$ \\
\midrule
\vanilla{} & LLM & LLM & $19.0_{\pm 2.0}$ \\
Samp LLM $+$ Plan NP & LLM & Numpy & $19.0_{\pm 0.0}$ \\
Samp NP $+$ Plan LLM & Numpy & LLM & $25.0_{\pm 2.6}$ \\
\hybridts & Numpy & Numpy & $\mathbf{37.0_{\pm 0.0}}$ \\
\bottomrule
\end{tabular}
\vspace{-4mm}
\end{table}

\begin{table*}[t]
  \centering
  \small
  \caption{LLM-call cost per 20-Questions trial.
    Tokens are OpenAI-format prompt/completion counts reported by the vLLM
    server. ``In:Out'' is the ratio of average input tokens to average
    output tokens. ``Wall'' is per-trial wall-clock time summed across LLM
    calls (concurrency $6$ on one \textsc{vLLM} instance, so absolute
    seconds contain server-side queueing). The \hybridts{} row also reflects
    the LLM-call profile of \hybriducb{} and \hybridgreedy{}, whose belief
    constructor is identical.}
  \label{tab:cost}
  \begin{tabular}{lcccccc}
  \toprule
  Method & LLM calls & Input tokens & Output tokens & Total tokens & In\,:\,Out & Wall (s) \\
  \midrule
  ICPI       & $89.7_{\pm 21.5}$ & $85\,836_{\pm 23\,648}$ & $4\,854_{\pm 3\,344}$ & $90\,689_{\pm 23\,252}$ & $18\,{:}\,1$ & $214_{\pm 140}$ \\
  ICRL       & $73.0_{\pm 2.8}$  & $87\,235_{\pm 3\,587}$  & $1\,499_{\pm 44}$     & $88\,734_{\pm 3\,631}$  & $58\,{:}\,1$ & $\phantom{00}70_{\pm 2}$ \\
  Reflexion  & $31.0_{\pm 8.5}$  & $42\,100_{\pm 14\,402}$ & $1\,022_{\pm 111}$    & $43\,121_{\pm 14\,508}$ & $41\,{:}\,1$ & $\phantom{00}48_{\pm 5}$ \\
  \vanilla   & $44.0_{\pm 2.8}$  & $27\,746_{\pm 3\,006}$  & $\phantom{0\,0}985_{\pm 98}$   & $28\,731_{\pm 3\,076}$  & $28\,{:}\,1$ & $\phantom{00}47_{\pm 5}$ \\
  \midrule
  \hybridts  & $\mathbf{\phantom{0}6.0_{\pm 0.0}}$ & $\mathbf{\phantom{0}2\,837_{\pm 22}}$ & $1\,928_{\pm 107}$ & $\mathbf{\phantom{0}4\,765_{\pm 119}}$ & $\mathbf{1.5\,{:}\,1}$ & $\phantom{00}84_{\pm 5}$ \\
  \bottomrule
  \end{tabular}
\vspace{-4mm}
\end{table*}

\begin{table}[t]
  \centering
  \small
  \caption{20-Questions solve rate across LLM backbones (Qwen2.5-72B-Instruct-AWQ/ Nemotron-3-Super-120 B).}
  \label{tab:20q_backbones}
  \begin{tabular}{lcc}
  \toprule
  Method & 72B $\uparrow$ & 120B $\uparrow$ \\
  \midrule
  ICPI      & $11.3_{\pm 0.9}$ & $21.7_{\pm 0.9}$ \\
  ICRL      & $\phantom{0}3.0_{\pm 0.8}$ & $\phantom{0}3.7_{\pm 1.9}$ \\
  Reflexion & $16.3_{\pm 2.6}$ & $25.7_{\pm 2.5}$ \\
  \vanilla  & $17.0_{\pm 0.0}$ & $22.3_{\pm 0.9}$ \\
  \midrule
  \hybridts     & $\mathbf{37.3_{\pm 0.9}}$ & $36.7_{\pm 0.5}$ \\
  \hybriducb    & $37.0_{\pm 0.0}$ & $\mathbf{37.0_{\pm 0.8}}$ \\
  \hybridgreedy & $37.0_{\pm 0.0}$ & $36.7_{\pm 1.2}$ \\
  \bottomrule
  \end{tabular}
\vspace{-4mm}
\end{table}

\section{Experiments}

We ask whether a
structured belief provides a valid interface to classical decision routines,
whether that interface remains useful when hypotheses must be inferred from
language, and whether the effects of belief construction, sampling, and planning
can be separated empirically. Table~\ref{tab:main_results} summarizes the three
evaluation regimes, while the appendix reports complete baselines, additional
conditions, secondary metrics, same-structure no-LLM controls, automatically
designed belief schemas, and API-Bank tool-use results.

\paragraph{Experimental setup.}
We evaluate Bernoulli bandits (T=100/1000), stochastic RiverSwim (well/reversed-hint), Combination Lock, Wordle,
20 Questions, and a customer-service bandit. Bernoulli instantiates the Thompson-sampling specialization of PSRL, RiverSwim
restores posterior sampling and multi-step planning in a stochastic tabular
MDP, and the remaining tasks extend PSRL to language-defined hypothesis spaces
in which the belief constructed from natural language. Unless otherwise noted,
all LLM-based methods use Qwen2.5-32B-Instruct as the backbone;
Table~\ref{tab:20q_backbones} reports a robustness study with larger backbones. Full experiment settings are provided in Appendix~\ref{app:additional experiments}.

\paragraph{Baselines and variants.}
Classical baselines include Random, $\epsilon$-greedy, UCB1
\citep{auer2002finite}, and exact Thompson sampling or PSRL
\citep{thompson1933likelihood,strens2000bayesian,osband2013more}. The LLM
baselines cover distinct approaches to adaptation: ICPI implements policy
iteration through prompting \citep{brooks2023icpi}, ICRL learns from interaction
history in context \citep{monea2024icrl}, and Reflexion uses verbal feedback
across trials \citep{shinn2023reflexion}. For the Bernoulli bandit, we
additionally include EVOLvE-AG
\citep{nie2024evolve}, an algorithm-guided LLM exploration method developed for
bandit settings. The
closest baseline is \vanilla{} \citep{arumugam2026llmpsrl}, which implements the
same posterior-update, sampling, and planning decomposition as RACER entirely
through LLM generation. Finally, \hybridts{}, \hybridgreedy{}, and
\hybriducb{} share the same belief constructor within each environment and
differ only in the classical rule used to consume its output. All the methods share the same prior for each task; LLM-based methods start with the same task description and prior prompts.

\paragraph{The structured belief preserves decision semantics.}
Panels A and B of Table~\ref{tab:main_results} test whether replacing a
conventional posterior with an LLM-constructed belief changes the exploration
algorithm implemented downstream. In the Thompson-sampling specialization,
\hybridts{} recovers the long-horizon behavior of its classical counterpart,
whereas the greedy consumer of the same belief fails to sustain exploration.
RiverSwim then restores the full PSRL structure: a stochastic MDP is sampled
from the belief and passed to a multi-step planner. RACER remains effective
without asking the LLM to approximate either operation, showing that semantic
belief construction can be substituted into the classical pipeline while
retaining explicit sampling and planning semantics.

\paragraph{One belief supports multiple exploration rules.}
Panel C of Table~\ref{tab:main_results} tests the primary purpose of the
interface: extending classical exploration to settings in which the relevant
epistemic state must first be constructed from language. Across the finite and
open-ended language tasks, the role-aligned agents improve over fully verbalized
PSRL and the implicit-learning agents. This supports the subroutine-assignment
claim: semantic interpretation benefits from an LLM, but the sampling and
optimization operations required by the exploration algorithm need not be
realized through free-form generation.

The ordering among \hybridts{}, \hybridgreedy{}, and \hybriducb{} varies across
tasks, since the constructor supplies a shared epistemic state while the
consumer determines how its uncertainty affects behavior.

\paragraph{Component controls localize the LLM's contribution.}
The belief-construction ablation separates semantic prior elicitation from
online belief revision (Table~\ref{tab:belief}). Both can contribute, but their
relative importance depends on where task-relevant information enters the
interaction. Prior elicitation is most useful when semantic knowledge can guide
early decisions, whereas online construction matters when subsequent
observations reveal relationships that must be incorporated into the epistemic
state. These results localize the useful role of the LLM to belief construction.

The 20-Questions factorial ablation independently varies the sampler and planner
(Table~\ref{tab:20q_2x2}). Correcting planning alone provides little benefit
when the preceding sample fails to realize the represented uncertainty.
Correcting sampling provides a partial recovery, while replacing both
verbalized operations gives the strongest result. Sampling fidelity and
planning quality are therefore distinct and cumulative bottlenecks. This empirical separation
matches the organization of Theorem~\ref{thm:decomposition}: each downstream
deviation is controlled by the module assigned to that interface. The belief
term can also be measured directly: in Combination Lock, the total-variation
distance between the constructed belief and the exact posterior decreases over
episodes (Appendix~\ref{app:fidelity}).

\paragraph{Controls without the LLM.}
With the schema, candidate set, and solver of \Racer{} held fixed, \Racer{}
solves more instances than exact elimination in Wordle and in 20 Questions with
natural-language answers, and more than an LLM-elicited prior followed by
rule-based updates (Appendix~\ref{app:no-llm}). Automatically designed belief
schemas perform comparably to manually specified ones
(Appendix~\ref{app:auto-schema}).

\paragraph{Robustness and efficiency.}
The role-aligned advantage persists across the evaluated backbones
(Table~\ref{tab:20q_backbones}), suggesting that it arises from the division of
labor. RACER also requires substantially fewer LLM invocations
and tokens than the fully verbalized pipeline (Table~\ref{tab:cost}), because
the LLM is no longer repeatedly called for operations that explicit routines
can perform.

\section{Conclusion}

Selecting a principled exploration algorithm does not by itself determine how an
LLM agent should implement it. RACER makes this distinction explicit by placing
the interface at a structured belief: the LLM constructs and updates the
task-specific epistemic state, while routines with explicit computational
semantics sample, summarize, and plan from it. This interface is
decision-compatible and reusable across posterior-sampling, greedy, and
optimistic exploration rules. Our analysis separates downstream deviation into
belief-construction, sampling, and planning terms and bounds the Bayesian
regret of RACER-PS in terms of belief fidelity, posterior disagreement, and
planner error. Empirically, RACER preserves the
behavior of classical Thompson sampling and PSRL in conventional environments,
extends their decision machinery to language-defined hypothesis spaces, and
localizes the useful LLM contribution to prior elicitation and online belief
construction while exposing distinct gaps from verbalized sampling and
planning. More broadly, these results suggest that algorithm-first LLM agents
should be designed around role-aligned interfaces rather than uniform LLM
realizations of every subroutine.

\section*{Acknowledgments}
H. Xiang, H. Zhang, and Q. Lu are supported by NSF \#2340049.

Generative AI tools were used to assist with language editing and
manuscript organization, and with drafting the pipeline diagrams.

\bibliography{aaai2027}

\clearpage
\appendix
\section{Related Work}\label{sec:related_works}

\subsection{Exploration in LLM Agents}

ReAct, Reflexion, ICRL, and related agent designs use reasoning traces, verbal feedback, memory, or in-context examples to adapt behavior across interaction \citep{yao2023react,shinn2023reflexion,monea2024icrl}. Controlled evaluations nevertheless show that LLMs often exploit too early or fail to collect information that resolves the relevant uncertainty \citep{krishnamurthy2024explore,nie2024evolve,klissarov2025modeling}. Algorithm distillation and supervised pretraining offer another route to in-context reinforcement learning \citep{laskin2023algorithm,lee2023supervised}, but exploration remains implicit in the learned behavior.

\subsection{Algorithm-First LLM Agents}

ICPI uses LLM components to implement policy iteration \citep{brooks2023icpi}. The closest work, \citep{arumugam2026llmpsrl}, implements the posterior update, posterior sample, and sample-conditioned policy of PSRL with separate LLMs. That work shows that an explicit RL algorithm can provide more reliable exploration than prompting an agent to adapt implicitly. We retain its algorithm-first perspective and ask a subsequent implementation question: which subroutines should remain inside the LLM once the algorithm has been selected? Related methods combine LLMs with confidence indices or Thompson-style mechanisms \citep{nie2024evolve,menet2026tosfit}, but they do not place a common structured belief between semantic inference and multiple classical decision rules.

\subsection{Belief Construction from Language}

LLMs can elicit informative priors and translate natural-language knowledge into probabilistic or predictive structure \citep{capstick2025autoelicit,gouk2024automated,zhu2024eliciting,requeima2024llmprocesses}. World-model and program-induction methods similarly use LLMs to propose explicit environment representations \citep{tang2024worldcoder,curtis2025llmguided}: WorldCoder builds an executable world model from interaction and plans with it externally, and Code World Models translate rules and trajectories into executable models consumed by a classical planner \citep{lehrach2026cwm}. These results motivate the use of an LLM on the belief side of the decision pipeline. \Racer{} differs from these methods in maintaining an online probabilistic belief that posterior-sampling, greedy, and optimistic rules share, with a role-specific error decomposition. Unlike one-time prior elicitation, this belief is updated online and drives the three rules without changing the constructor, so the representation must preserve uncertainty, admit repeated updates, and support the operations required by the downstream decision rule.

\subsection{Sampling, Planning, and Modular Computation}

Directly generated numbers and categorical choices can deviate from a requested probability distribution \citep{gu2025dice,zhao2026dice}. Typicality preferences in language generation can further concentrate responses around representative outputs \citep{zhang2025verbalized}. Planning benchmarks also expose failures in executable and optimal plan generation \citep{valmeekam2023planning}. LLM-Modulo, LLM+P, PAL, and Program of Thoughts address related limitations by assigning semantic formulation to the LLM and exact computation to external procedures \citep{kambhampati2024modulo,liu2023llmp,gao2023pal,chen2023pot}. These methods externalize computation; \Racer{} targets agent-level exploration through role alignment, in which the LLM constructs and updates a probabilistic belief while classical routines sample and plan from it, and the belief is the shared object on which sampling, greedy control, and optimistic control operate.

\begin{figure*}[t]
\centering
\includegraphics[width=\textwidth]{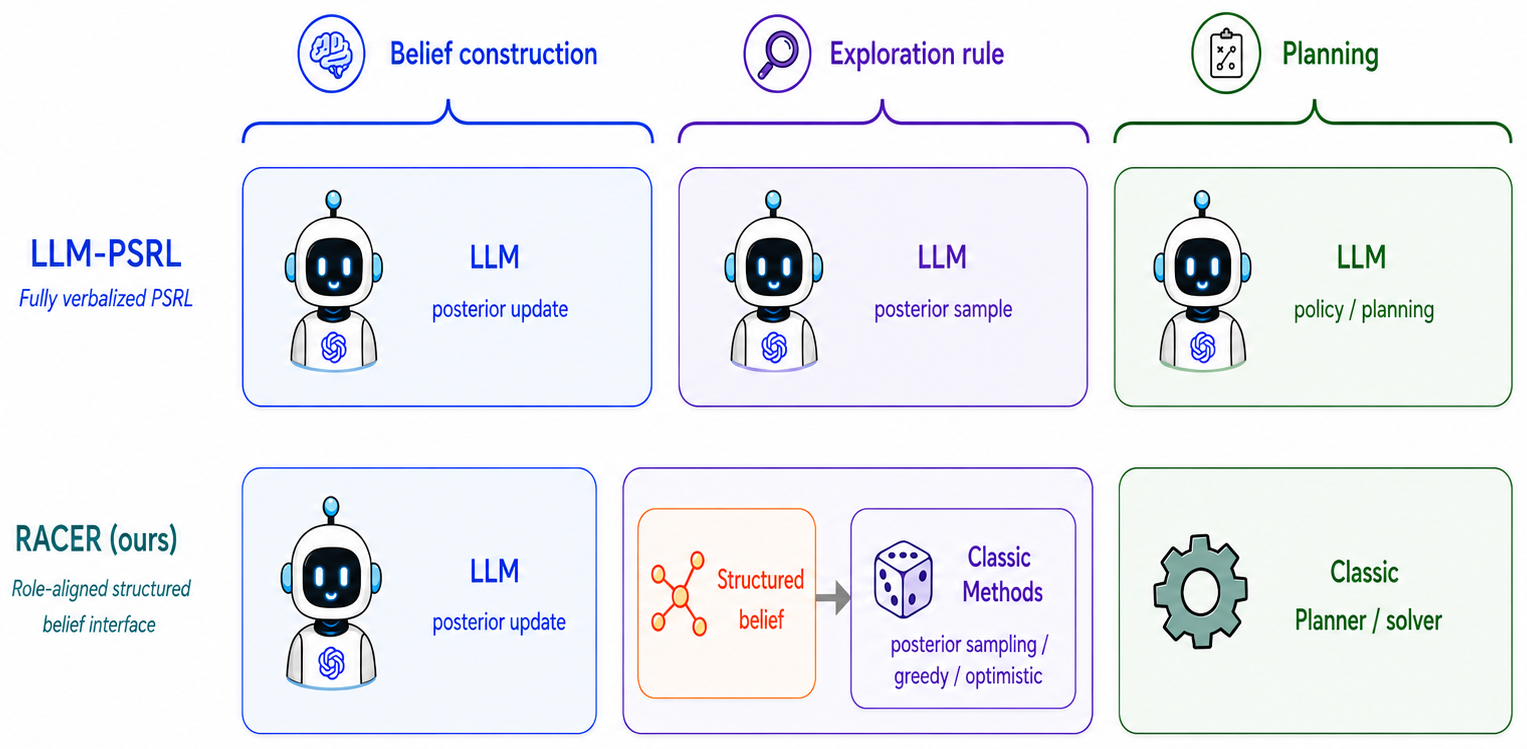}
\caption{Architectural comparison between LLM-PSRL and RACER.
LLM-PSRL realizes posterior updating, posterior sampling, and planning through
LLM generation. RACER assigns the LLM only to structured belief construction;
explicit exploration rules and classical planners or solvers consume the
resulting belief.}\label{fig:racer_positioning}
\end{figure*}

\section{Architectural Difference from LLM-PSRL}
\label{sec:llmpsrl-comparison}

RACER and LLM-PSRL share the algorithm-first premise that exploration should
follow an explicit decision rule rather than emerge implicitly from prompting.
Their difference lies in how the subroutines of that rule are realized.
LLM-PSRL represents the posterior in free-form language and uses LLM generation
for posterior updating, posterior sampling, and sample-conditioned planning.
RACER retains the LLM only for the semantically demanding step of constructing
and updating the belief, but requires its output to instantiate a validated,
machine-readable distribution $q_{\theta_k}$.

The structured belief then forms a computational boundary between language
interpretation and decision-making. Explicit routines sample from
$q_{\theta_k}$, reduce it to a point estimate or confidence object, and invoke a
classical planner or task solver. Thus, \racerps{} preserves the posterior-
sampling decision rule of LLM-PSRL while replacing verbalized sampling and
planning with operations that implement their required semantics directly.
Moreover, the same constructed belief supports \racergreedy{} and \racerucb{}
without changing the belief constructor. Figure~\ref{fig:racer_positioning}
summarizes this distinction.
\begin{table*}[t]
\centering
\small
\setlength{\tabcolsep}{3.2pt}
\caption{Task-specific instantiations of the shared RACER interface.}
\label{tab:task-interfaces}
\begin{tabular}{lll}
\toprule
Environment & Structured belief & Explicit downstream routine \\
\midrule
Bernoulli
& Arm-reward parameters
& Sampling or arm-selection rule \\

RiverSwim
& Transition and reward parameters
& MDP sampling and tabular planning \\

Combination Lock
& Distribution over hidden codes
& Hypothesis sampling and task solver \\

Wordle
& Distribution over target words
& Sampling and constrained word solver \\

20 Questions
& Distribution over candidate objects
& Sampling and information-gain solver \\

Customer service
& Weighted diagnostic support
& Rule-specific decision routine \\
\bottomrule
\end{tabular}
\end{table*}

\begin{table}[t]
  \centering
  \small
  \caption{Group A: Pure K-armed bandit (Bernoulli, $K{=}5$). Cumulative regret, lower is better.}
  \label{tab:group_c}
  \setlength{\tabcolsep}{3pt}
  \begin{tabular}{lcc}
  \toprule
  Method & Bernoulli ($T{=}100$) $\downarrow$ & Bernoulli ($T{=}1000$) $\downarrow$ \\
  \midrule
  Random & $20.34 \pm 1.52$ & $160.11 \pm \phantom{0}2.53$ \\
  UCB1 & $14.29 \pm 1.66$ & $\phantom{0}87.46 \pm 11.43$ \\
  $\epsilon$-greedy & $\phantom{0}8.94 \pm 6.30$ & $\phantom{0}48.74 \pm 38.85$ \\
  \textsc{Classical} & $\phantom{0}9.62 \pm 3.36$ & $\mathbf{\phantom{0}34.91 \pm 18.49}$ \\
  ICPI & $\phantom{0}3.47 \pm 3.93$ & $\phantom{0}43.62 \pm 30.25$ \\
  ICRL & $\phantom{0}3.39 \pm 2.52$ & $\phantom{0}85.57 \pm 58.68$ \\
  Reflexion & $\phantom{0}4.69 \pm 5.11$ & $\phantom{0}70.97 \pm 82.65$ \\
  EVOLvE-AG & $\phantom{0}3.38 \pm 3.06$ & $\phantom{0}61.36 \pm 86.49$ \\
  \vanilla & $\phantom{0}4.54 \pm 1.78$ & $\phantom{0}46.86 \pm 74.12$ \\
  \midrule
  \hybridts & $\phantom{0}3.33 \pm 1.78$ & $\mathbf{\phantom{0}34.92 \pm 18.26}$ \\
  \hybriducb & $\phantom{0}3.66 \pm 2.10$ & $\phantom{0}37.79 \pm 14.61$ \\
  \hybridgreedy & $\mathbf{\phantom{0}2.31 \pm 1.71}$ & $\phantom{0}92.06 \pm 98.94$ \\
  \bottomrule
  \end{tabular}
\end{table}

\begin{table}[t]
\centering
\small
\caption{Group B: Traditional tabular MDP (RiverSwim, $S{=}3$, $H{=}6$, $K{=}40$, ). Cumulative regret, lower is better. Well-specified vs.\ reversed-hint (misspec) LLM prior. Methods above the midrule use uniform prior; below use the LLM Prior.}
\label{tab:group_a}
\begin{tabular}{lcc}
\toprule
Method & RS (well) $\downarrow$ & RS (mis) $\downarrow$ \\
\midrule
\multicolumn{3}{l}{\emph{Uniform prior}} \\
Random & $45.66 \pm \phantom{0}2.87$ & $45.66 \pm \phantom{0}2.84$ \\
UCB1 & $42.17 \pm \phantom{0}3.68$ & $42.17 \pm \phantom{0}3.63$ \\
$\epsilon$-greedy & $48.52 \pm \phantom{0}1.10$ & $48.52 \pm \phantom{0}1.09$ \\
\textsc{Classical} & $14.12 \pm 10.97$ & $14.12 \pm 10.83$ \\
\midrule
\multicolumn{3}{l}{\emph{LLM Prior}} \\
UCB1 & $39.09 \pm \phantom{0}3.36$ & $35.76 \pm \phantom{0}4.76$ \\
$\epsilon$-greedy & $11.94 \pm \phantom{0}6.34$ & $39.52 \pm 12.43$ \\
\textsc{Classical}-TS & $13.03 \pm 13.35$ & $\phantom{0}8.06 \pm 14.24$ \\
ICPI & $47.99 \pm \phantom{0}1.85$ & $45.46 \pm \phantom{0}3.87$ \\
ICRL & $30.21 \pm 16.69$ & $49.04 \pm \phantom{0}3.77$ \\
Reflexion & $24.40 \pm 21.32$ & $47.54 \pm \phantom{0}8.58$ \\
\vanilla & $15.89 \pm \phantom{0}8.15$ & $18.32 \pm 22.19$ \\
\midrule
\hybridts & $\phantom{0}9.51 \pm 11.70$ & $12.66 \pm 18.02$ \\
\hybriducb & $\mathbf{\phantom{0}5.23 \pm \phantom{0}9.08}$ & $\mathbf{\phantom{0}3.70 \pm 12.54}$ \\
\hybridgreedy & $\phantom{0}5.28 \pm 10.96$ & $19.79 \pm 24.19$ \\
\bottomrule
\end{tabular}
\end{table}

\begin{table*}[t]
  \centering
  \small
  \setlength{\tabcolsep}{5pt}
  \caption{Group C: Language-structured hypothesis-space tasks. Wordle, Combination Lock, and 20Q are aggregated over 3 replicate seeds per trial (40 trials, mean $\pm$ SD across the 3 seed means); Solved is the number of trials solved out of 40. $g$ is mean guesses and $a$ is mean attempts on solved trials, both lower is better. CSB-misspec reports cumulative regret ($n{=}194$).}
  \label{tab:group_b}
  \begin{tabular}{lccccccc}
  \toprule
  & \multicolumn{2}{c}{Wordle} & \multicolumn{2}{c}{Comb.\ Lock} & 20Q & CSB-mis \\
  \cmidrule(lr){2-3} \cmidrule(lr){4-5} \cmidrule(lr){6-6} \cmidrule(lr){7-7}
  Method & Solved $\uparrow$ & $g$ $\downarrow$ & Solved $\uparrow$ & $a$ $\downarrow$ & Solved $\uparrow$ & Regret $\downarrow$ \\
  \midrule
  ICPI & $\phantom{0}8.0_{\pm 0.0}$ & $5.48$ & $23.3_{\pm 1.5}$ & $5.97$ & $15.3_{\pm 0.6}$ & $18.83 \pm 9.75$ \\
  ICRL & $\phantom{0}4.3_{\pm 1.2}$ & $5.71$ & $20.0_{\pm 2.0}$ & $6.38$ & $0.7_{\pm 0.5}$ & $12.10 \pm 9.34$ \\
  Reflexion & $\phantom{0}3.7_{\pm 0.6}$ & $5.59$ & $\phantom{0}8.3_{\pm 0.6}$ & $6.96$ & $\phantom{0}0.3_{\pm 0.6}$ & $14.27 \pm 9.28$ \\
  \vanilla & $17.7_{\pm 0.6}$ & $5.08$ & $36.7_{\pm 1.5}$ & $4.27$ & $19.0_{\pm 2.0}$ & $20.77 \pm 5.25$ \\
  \midrule
  \hybridts & $\mathbf{22.0_{\pm 3.6}}$ & $4.75$ & $\mathbf{40.0_{\pm 0.0}}$ & $\mathbf{3.30}$ & $\mathbf{37.0_{\pm 0.0}}$ & $16.56 \pm 5.44$ \\
  \hybriducb & $19.3_{\pm 2.1}$ & $\mathbf{4.58}$ & $37.0_{\pm 1.0}$ & $3.42$ & $33.3_{\pm 1.2}$ & $13.08 \pm 6.23$ \\
  \hybridgreedy & $19.0_{\pm 1.0}$ & $4.64$ & $37.0_{\pm 1.0}$ & $3.45$ & $34.0_{\pm 1.7}$ & $\mathbf{\phantom{0}9.37 \pm 9.52}$ \\
  \bottomrule
  \end{tabular}
\end{table*}

\section{Proofs for Section~\ref{sec:theory}}
\label{app:theory}
Throughout, let $(\mathcal{Z},\mathcal{B})$ denote the measurable
hypothesis space. For probability measures $p$ and $q$ on
$(\mathcal{Z},\mathcal{B})$, define
\[
\operatorname{TV}(p,q)
:=
\sup_{A\in\mathcal{B}}
|p(A)-q(A)|.
\]
If $p$ and $q$ admit densities with respect to a common dominating
measure $\mu$, then
\[
\operatorname{TV}(p,q)
=
\frac{1}{2}
\int
\left|
\frac{dp}{d\mu}
-
\frac{dq}{d\mu}
\right|
\,d\mu.
\]

For the proofs below, the episodic return is
$
J_{\mathcal{M}}(\pi)
:=
\mathbb{E}_{s_1\sim\rho}
\left[
V^\pi_{\mathcal{M},1}(s_1)
\right],
$
where $\rho$ is the initial-state distribution in the MDP definition.
Throughout this appendix, $\mathcal{H}_k$ denotes the history available
before episode $k$, and
\[
\mathbb{E}_k[\,\cdot\,]
:=
\mathbb{E}
\!\left[
\,\cdot\,
\mid
d,\mathcal{H}_k,\theta_{k-1}
\right].
\]
The true MDP $\mathcal{M}^{\star}$ is drawn from the prior, per-step
rewards lie in $[0,1]$, and episodic returns lie in $[0,H]$. We write
$J_{\mathcal{M}}^{\star}:=\sup_{\pi}J_{\mathcal{M}}(\pi)$. Throughout the Bayesian-regret analysis, every candidate MDP is assumed
to admit an optimal policy, and $\Gamma$ is assumed to be a measurable
selector satisfying
\[
J_m(\Gamma(m))=J_m^{\star}
\qquad
\text{for every candidate MDP }m.
\]
All posterior and algorithmic samples are generated using fresh randomness
that is conditionally independent of $\mathcal{M}^{\star}$ given
$(d,\mathcal{H}_k,\theta_{k-1})$.

\subsection{Preliminary Results}

\begin{lemma}[Bounded-function total-variation bound]
\label{lem:tv}
Let $p$ and $q$ be probability measures on the same measurable space,
and let $f$ be measurable with
$\sup f-\inf f\leq B$. Then
\begin{equation}
\left|
\mathbb{E}_{p}[f]
-
\mathbb{E}_{q}[f]
\right|
\leq
B\operatorname{TV}(p,q).
\label{eq:tv-function-bound}
\end{equation}
\end{lemma}

\begin{proof}
The result is immediate when $B=0$. Otherwise, shifting and rescaling
gives
$h:=(f-\inf f)/B\in[0,1]$.
Thus we have,
\begin{equation}
\mathbb{E}_{p}[h]-\mathbb{E}_{q}[h]
=
\int_{0}^{1}
\left\{
p(h>t)-q(h>t)
\right\}
\,dt .
\end{equation}
For every $t$, the absolute value of the integrand is at most
$\operatorname{TV}(p,q)$. Taking absolute values and multiplying by
$B$ proves Equation~\eqref{eq:tv-function-bound}.
\end{proof}

\begin{lemma}[Posterior-sampling identity]
\label{lem:ps-identity}
Let
$\mathcal{M}^{(k)}
\sim
\mathbb{P}\!\left(
\mathcal{M}^{\star}\in\cdot
\mid
d,\mathcal{H}_k,\theta_{k-1}
\right)$.
For every bounded measurable function
$\phi_k(\mathcal{H}_k,m)$,
\begin{equation}
\mathbb{E}_k
\left[
\phi_k(
\mathcal{H}_k,
\mathcal{M}^{\star})
\right]
=
\mathbb{E}_k
\left[
\phi_k(
\mathcal{H}_k,
\mathcal{M}^{(k)})
\right].
\label{eq:ps-identity}
\end{equation}
In particular, if $\Gamma(m)$ is optimal for model $m$, then
\begin{equation}
\mathbb{E}_k
\left[
J_{\mathcal{M}^{\star}}^{\star}
\right]
=
\mathbb{E}_k
\left[
J_{\mathcal{M}^{(k)}}
\bigl(
\Gamma(\mathcal{M}^{(k)})
\bigr)
\right].
\label{eq:ps-optimal-value}
\end{equation}
\end{lemma}

\begin{proof}
Conditional on $(d,\mathcal{H}_k,\theta_{k-1})$, both
$\mathcal{M}^{\star}$ and $\mathcal{M}^{(k)}$ have distribution $p_k$. Hence both sides of
Equation~\eqref{eq:ps-identity} equal the integral of
$\phi_k(\mathcal{H}_k,m)$ with respect to that law.
Applying the identity to
$\phi_k(\mathcal{H}_k,m)=J_m^{\star}$ and using
$J_m^{\star}=J_m(\Gamma(m))$ proves
Equation~\eqref{eq:ps-optimal-value}.
\end{proof}

\subsection{Proof of Theorem~\ref{thm:decomposition}}

\begin{proof}
The proof only requires that the real-valued maps
$G_k,\widehat G_k\colon\mathcal{Z}\to\mathbb{R}$
be $\mathcal{B}$-measurable; this is the measurability condition used
throughout the argument.

Set
\begin{equation}
\Delta_k
:=
\mathbb{E}_{p_k}[G_k]
-
\mathbb{E}_{\widetilde q_k}[\widehat G_k].
\end{equation}
Adding and subtracting
$\mathbb{E}_{q_k}[G_k]$ and
$\mathbb{E}_{\widetilde q_k}[G_k]$ gives
\begin{align}
|\Delta_k|
\leq{}&
\left|
\mathbb{E}_{p_k}[G_k]
-
\mathbb{E}_{q_k}[G_k]
\right|
\nonumber\\
&+
\left|
\mathbb{E}_{q_k}[G_k]
-
\mathbb{E}_{\widetilde q_k}[G_k]
\right|
\nonumber\\
&+
\left|
\mathbb{E}_{\widetilde q_k}[G_k]
-
\mathbb{E}_{\widetilde q_k}[\widehat G_k]
\right|.
\label{eq:appendix-three-terms}
\end{align}

Since $G_k(z)\in[0,H]$, Lemma~\ref{lem:tv} bounds the first
two terms by
$H\operatorname{TV}(p_k,q_k)$ and
$H\operatorname{TV}(q_k,\widetilde q_k)$, respectively.
For the final term,
\begin{align}
&
\left|
\mathbb{E}_{\widetilde q_k}
[G_k-\widehat G_k]
\right|
\nonumber\leq
\mathbb{E}_{\widetilde q_k}
\left[
|G_k-\widehat G_k|
\right]
\leq
\epsilon_k^{\mathrm{plan}},
\end{align}
where the last inequality follows from
Equation~\eqref{eq:planner-error}.
Substitution into Equation~\eqref{eq:appendix-three-terms} proves
Equation~\eqref{eq:decomposition}.
\end{proof}

\paragraph{Interpretation and scope.}
Theorem~\ref{thm:decomposition} is a fixed-history stability result.
It applies to any common measurable hypothesis space on which
$p_k$, $q_k$, and $\widetilde q_k$ are defined. Its three terms
measure the distortions introduced by belief construction, sampling,
and planning, respectively. The result does not require $p_k$ to be
a Bayesian posterior.

For an exact classical sampler,
$\widetilde q_k=q_k$, and the sampling term is zero. If
$\Gamma$ and $\widehat\Gamma$ are the same deterministic planner with
the same tie-breaking rule, the planning term is also zero. Otherwise,
$\epsilon_k^{\mathrm{plan}}$ measures their value difference in the
true environment.

\subsection{Proof of Corollary~\ref{cor:regret}}

\begin{proof}
Here and below,
$\varepsilon_k^{\mathrm{bel}}\geq 0$
denotes the deterministic upper bound in
Equation~\eqref{eq:belief-fidelity}.
Let
$\widehat{\mathcal{M}}^{(k)}
\sim q_{\theta_{k-1}}$
denote the model sampled by \racerps{}, and let
\begin{equation}
\pi^{(k)}
:=
\widehat\Gamma(
\widehat{\mathcal{M}}^{(k)})
\end{equation}
be its deployed policy.

Fix episode $k$ and condition on
$(d,\mathcal{H}_k,\theta_{k-1})$. Introduce an exact
posterior sample
$\mathcal{M}^{(k)}\sim p_k$ and add and subtract the values of the
reference planner under $\mathcal{M}^{(k)}$ and
$\widehat{\mathcal{M}}^{(k)}$. The conditional episode regret becomes
\begin{equation}
\mathbb{E}_k
\left[
J_{\mathcal{M}^{\star}}^{\star}
-
J_{\mathcal{M}^{\star}}(\pi^{(k)})
\right]
=
A_k+B_k+C_k,
\label{eq:appendix-abc}
\end{equation}
where
\begin{align}
A_k
&:=
\mathbb{E}_k
\left[
J_{\mathcal{M}^{\star}}^{\star}
\right]
-
\mathbb{E}_k
\left[
J_{\mathcal{M}^{\star}}
\bigl(
\Gamma(\mathcal{M}^{(k)})
\bigr)
\right],
\label{eq:appendix-A}
\\
B_k
&:=
\mathbb{E}_k
\left[
J_{\mathcal{M}^{\star}}
\bigl(
\Gamma(\mathcal{M}^{(k)})
\bigr)
\right]
-
\mathbb{E}_k
\left[
J_{\mathcal{M}^{\star}}
\bigl(
\Gamma(
\widehat{\mathcal{M}}^{(k)})
\bigr)
\right],
\label{eq:appendix-B}
\\
C_k
&:=
\mathbb{E}_k
\left[
J_{\mathcal{M}^{\star}}
\bigl(
\Gamma(
\widehat{\mathcal{M}}^{(k)})
\bigr)
\right]
-
\mathbb{E}_k
\left[
J_{\mathcal{M}^{\star}}
\bigl(
\widehat\Gamma(
\widehat{\mathcal{M}}^{(k)})
\bigr)
\right].
\label{eq:appendix-C}
\end{align}

For $A_k$, Lemma~\ref{lem:ps-identity} gives
\begin{align}
A_k
={}&
\mathbb{E}_k
\left[
J_{\mathcal{M}^{(k)}}
\bigl(
\Gamma(\mathcal{M}^{(k)})
\bigr)
\right]
-
\mathbb{E}_k
\left[
J_{\mathcal{M}^{\star}}
\bigl(
\Gamma(\mathcal{M}^{(k)})
\bigr)
\right].
\end{align}
Therefore, using
$\mathbb{E}[X]\leq\mathbb{E}[|X|]$ and
Equation~\eqref{eq:posterior-disagreement},
\begin{equation}
A_k
\leq
\delta_k^{\mathrm{ps}}.
\label{eq:A-bound}
\end{equation}

For $B_k$, define, for fixed $m$,
\begin{equation}
h_k(m)
:=
\mathbb{E}_k
\left[
J_{\mathcal{M}^{\star}}
\bigl(
\Gamma(m)
\bigr)
\right].
\label{eq:conditional-value-map}
\end{equation}
Because $\mathcal{M}^{(k)}$ and
$\widehat{\mathcal{M}}^{(k)}$ are each conditionally independent of
$\mathcal{M}^{\star}$ given
$(d,\mathcal{H}_k,\theta_{k-1})$, and have conditional laws
$p_k$ and $q_{\theta_{k-1}}$, respectively,
\begin{equation}
B_k
=
\mathbb{E}_{m\sim p_k}[h_k(m)]
-
\mathbb{E}_{m\sim q_{\theta_{k-1}}}[h_k(m)].
\end{equation}
Since $h_k(m)\in[0,H]$, Lemma~\ref{lem:tv} gives
\begin{equation}
|B_k|
\leq
H\operatorname{TV}
\left(
p_k,
q_{\theta_{k-1}}
\right).
\label{eq:B-bound}
\end{equation}

For $C_k$, the planner condition gives
\begin{equation}
C_k
\leq
|C_k|
\leq
\epsilon_k^{\mathrm{plan}}.
\label{eq:C-bound}
\end{equation}
Combining Equations~\eqref{eq:appendix-abc}--\eqref{eq:C-bound}
yields
\begin{align}
&
\mathbb{E}_k
\left[
J_{\mathcal{M}^{\star}}^{\star}
\!-\!
J_{\mathcal{M}^{\star}}(\pi^{(k)})
\right]
\leq
\delta_k^{\mathrm{ps}}
+
H\operatorname{TV}
\left(
p_k,
q_{\theta_{k-1}}
\right)
+
\epsilon_k^{\mathrm{plan}}.
\label{eq:conditional-regret-bound}
\end{align}
Taking outer expectations, applying
Equation~\eqref{eq:belief-fidelity}, and summing over
$k=1,\ldots,K$ proves Equation~\eqref{eq:regret-decomp}.
\end{proof}

\subsection{Meaning, Scope, and Convergence}

\paragraph{Decision-relevant posterior uncertainty.}
The quantity $\delta_k^{\mathrm{ps}}$ measures disagreement on the
policy induced by a posterior sample. Its convergence therefore requires
value consistency on posterior-sampled policies rather than uniform
identification of the entire MDP or uniform value accuracy over every
policy. Uncertainty may remain in model components that do not affect
the selected policies.

\paragraph{Belief fidelity.}
Equation~\eqref{eq:belief-fidelity} compares the constructed belief
with the exact posterior along the history generated by \racerps{}.
It is a trajectory-dependent approximation condition, and it contributes
at most $H\varepsilon_k^{\mathrm{bel}}$ to the expected regret in
episode $k$. The comparison requires both distributions to be defined
on the same MDP hypothesis space.

\paragraph{Planning error.}
The quantity $\epsilon_k^{\mathrm{plan}}$ controls the value difference
between $\Gamma(m)$ and $\widehat\Gamma(m)$ in the true environment.
It is zero when the reference and implemented planners are the same
deterministic solver with the same tie-breaking rule. A solver guarantee
stated only for performance inside the sampled model requires an
additional model-transfer argument before it implies
Equation~\eqref{eq:planner-error}.

\paragraph{Convergence rates.}
Since episodic returns lie in $[0,H]$,
$0\leq\delta_k^{\mathrm{ps}}\leq H$. Define
\begin{equation}
r_k
:=
\mathbb{E}
\left[
\delta_k^{\mathrm{ps}}
\right]
+
H\varepsilon_k^{\mathrm{bel}}
+
\epsilon_k^{\mathrm{plan}}.
\end{equation}
Equation~\eqref{eq:regret-decomp} gives
\begin{equation}
\mathrm{BR}(K)
\leq
\sum_{k=1}^{K}r_k.
\end{equation}
Consequently, $r_k\to0$ implies
$\mathrm{BR}(K)=o(K)$ by Ces\`aro convergence. More generally, if
$r_k=O(k^{-\alpha})$ for some $\alpha>0$, then
\begin{equation}
\mathrm{BR}(K)
=
\begin{cases}
O(K^{1-\alpha}),
& 0<\alpha<1,
\\
O(\log K),
& \alpha=1,
\\
O(1),
& \alpha>1.
\end{cases}
\label{eq:general-convergence-rates}
\end{equation}
In particular, $r_k=O(k^{-1/2})$ yields
$\mathrm{BR}(K)=O(\sqrt{K})$ for fixed $H$ and problem-dependent
constants.

Posterior value consistency commonly arises in identifiable finite
models and regular parametric models when interaction supplies
sufficient information about decision-relevant parameters. A parameter
contraction rate of order $k^{-1/2}$ can transfer to the same order for
$\delta_k^{\mathrm{ps}}$ when policy values depend locally and
Lipschitz-continuously on the model parameters. Under adaptive
interaction, the effective rate is governed by state--action visitation
and may be slower when informative regions are rarely observed. The
corollary therefore isolates the regret consequence of concentration
without imposing a universal concentration rate.

\paragraph{Applicability.}
Corollary~\ref{cor:regret} applies to the posterior-sampling
specialization in which the constructed belief and exact posterior are
defined on the same MDP space. It allows approximate belief construction
and approximate planning through explicit additive terms. An inexact
sampler can be handled by adding the sampling total-variation term from
Theorem~\ref{thm:decomposition}. Greedy and optimistic variants require
separate structural or confidence-set analyses and are outside the scope
of this corollary.

\section{Additional Experiments}
\label{app:additional experiments}

\subsection{Task Interfaces}
\label{app:repro:prompts}

Across environments, RACER changes only the task-specific hypothesis and belief
family while retaining the same computational boundary: the LLM constructs or
updates a structured belief, and explicit routines perform sampling,
summarization, confidence construction, and planning.
Table~\ref{tab:task-interfaces} summarizes these task-specific instantiations.

\subsection{Implementation and Reporting Details}
\label{app:implementation}

All main experiments involving LLMs use Qwen2.5-32B-Instruct. The
20-Questions backbone study changes the foundation model while holding the task
interface and downstream routines fixed. Within each environment, methods
receive the same environment-generated task information, legal action space,
observations, rewards, and interaction budget. The three RACER variants use the
same belief-construction prompts and schema and differ only in the explicit rule
that consumes the resulting belief.

Unless otherwise specified in a table caption, each configuration is evaluated
on 40 matched task instances with three independent agent seeds. Tables report
the mean and standard deviation; task-specific horizons, sample sizes, and
metrics are stated in their captions. For regret, $\pm$ is the standard
deviation across trials; for solve counts, it is the standard deviation across
seeds. Decoding settings are fixed within each
method.

All LLM-based methods use the same parsing protocol and retry invalid or
unparseable outputs up to three times.

\subsection{Prompt Examples}

\label{app:20q-prompts}

To make the role assignment concrete, we show the prior-elicitation and online
belief-update prompts used in the main 20-Questions configuration. The full
66-entity list is abbreviated below only for space.

\paragraph{Prior elicitation.}
The same elicitation call is used by all methods that consume an informed
prior.

\begin{quote}
\footnotesize\ttfamily
\textbf{[SYSTEM]}\\
You are providing a Bayesian prior for a 20-Questions game over a fixed
66-entity dataset.\\
DISTRIBUTION FAMILY: Categorical over the 66 entities. Classical default =
UNIFORM Dirichlet over all 66. You provide an INFORMED prior by emitting a
category-matching subset with weights.\\
YOUR ROLE: given a category label (animal/object/person) and the full
66-entity list, emit the subset of entities you believe belong to the
category, with relative weights inside the subset summing to 1.0.\\
Rules:\\
-- Each name MUST appear in the provided entity list,
character-for-character.\\
-- Include EVERY entity belonging to the category.\\
-- Weights are non-negative and sum to 1.0.\\
-- Categories: animal \textbar{} object \textbar{} person.\\
Output STRICT JSON only:\\
\{"candidates": [\{"name": "...", "weight": w\}, ...]\}\\[3pt]

\textbf{[USER]}\\
Category: animal\\
Entity list (66 names): [FULL ENTITY LIST]\\
List EVERY entity from the above that belongs to the category, with weights
summing to 1.0.
\end{quote}

\paragraph{Online belief update.}
The following prompt corresponds to the configuration used for the main
20-Questions result.

\begin{quote}
\footnotesize\ttfamily
\textbf{[SYSTEM]}\\
You are a Bayesian reasoner for a 20-Questions guessing game.\\
You are given:\\
-- A category (broad domain hint).\\
-- The qa\_history: past yes/no questions and answers; each answer rules out
entities that disagree.\\
-- The full\_pool: the complete 66-entity candidate pool.\\
Your task is to emit up to K plausible entity names that are CONSISTENT with
all past yes/no answers. You may draw from the full pool for inspiration, but
the final K must be your top plausibility ranking. Weights reflect posterior
confidence and sum to 1.0.\\
Output STRICT JSON only:\\
\{"top\_k": [\{"name": "ENTITY", "weight": w\}, ...]\}\\[3pt]

\textbf{[USER]}\\
Category: animal\\
Q\&A history:\\
Q1: Does it have fur? -> yes\\
Q2: Does it live in water? -> no\\
Full entity pool: [FULL ENTITY LIST]\\
Emit up to 30 plausible entity names consistent with all past answers, with
weights summing to 1.0.
\end{quote}

The complete entity pool is also provided to the compared LLM baselines; these
prompts therefore introduce no additional task information. Neither prompt
contains the target identity or any unobserved answer. The LLM emits only the
belief support and weights. Schema validation, posterior sampling, and information-gain planning are
performed by explicit routines outside the LLM.

\subsection{Complete Task-Level Results}
\label{app:complete-results}

Table~\ref{tab:main_results} reports the primary metric for one representative
condition from each evaluation regime. Tables~\ref{tab:group_c},
\ref{tab:group_a}, and \ref{tab:group_b} provide the complete baselines,
additional conditions, and secondary metrics.

\paragraph{Bernoulli bandits.}
Table~\ref{tab:group_c} supplements the long-horizon result in the main paper
with the $T{=}100$ condition and the complete set of classical and LLM
baselines. The short horizon emphasizes the influence of the initial belief on
early decisions, whereas the long horizon tests whether the downstream rule
continues to realize uncertainty through exploration. In particular,
\hybridts{} approaches classical TS at $T{=}1000$, while the
greedy consumer of the same belief becomes less reliable as sustained
exploration is required.

\paragraph{Stochastic RiverSwim.}
Table~\ref{tab:group_a} reports both uniform-prior controls and methods that
consume an LLM-elicited prior under well-specified and reversed-hint
conditions. In the reversed-hint condition, the task hint exchanges the reward
descriptions of the two ends of the chain, causing the elicited prior to favor
the opposite direction. The true transition dynamics and rewards remain
unchanged. Task instances, interaction budgets, belief schemas, online
observations, downstream consumers, planners, and evaluation metrics are
otherwise identical across the two conditions. Methods using a uniform prior
do not consume the hint and therefore serve as condition-level controls. This
comparison shows that the structured interface preserves the semantics of
sampling and planning but does not eliminate error introduced by a misleading
initial belief.

\paragraph{Language-defined hypothesis spaces.}
Table~\ref{tab:group_b} expands the language-task results with the complete
baseline set and secondary interaction-efficiency metrics. For Wordle,
Combination Lock, and 20 Questions, \emph{Solved} is the number of successful
trials out of $40$; $g$ and $a$ respectively report the mean number of guesses
or attempts among solved trials. The customer-service bandit instead reports
cumulative regret over the $194$ evaluated instances. These results show that
the same belief interface can support posterior-sampling, optimistic, and
point-summary consumers, while the strongest consumer can vary with the
decision problem; they are not intended to establish a universal ordering
among the three exploration rules.

\subsection{Same-Structure Controls without the LLM}
\label{app:no-llm}

These controls keep the hypothesis space, schema, candidate set, and solver of
\Racer{} and replace the LLM belief update with exact elimination. Wordle follows
the no-dictionary protocol of \vanilla{}. In 20 Questions, the 66 entities, exact
elimination, and the information-gain solver are fixed, and only the
interpretation of the answers changes: a share of the answers is given in
natural language instead of yes/no. The two pipelines coincide when all answers
are yes/no, and the gap in favor of \Racer{} grows as the share of
natural-language answers increases (Table~\ref{tab:no-llm-20q}). In Wordle, \Racer{} solves more instances
than exact elimination, and in Combination Lock its number of attempts is close
to that of the Bayes-optimal policy (Table~\ref{tab:no-llm-games}).

\begin{table}[h]
\centering
\small
\caption{20 Questions with the same schema, candidate set, and solver; the
no-LLM pipeline uses exact elimination. Solved out of 40.}
\label{tab:no-llm-20q}
\begin{tabular}{lcc}
\toprule
Natural-language answers & No LLM & \Racer{} \\
\midrule
0\%   & 37  & 37 \\
50\%  & 13  & 30.3 \\
100\% & 2.7 & 22.3 \\
\bottomrule
\end{tabular}
\end{table}

\begin{table}[h]
\centering
\small
\caption{Wordle and Combination Lock with the same schema, candidate set, and
solver; the no-LLM pipeline uses exact elimination.}
\label{tab:no-llm-games}
\begin{tabular}{lcc}
\toprule
Method & Wordle solved $\uparrow$ & Lock attempts $\downarrow$ \\
\midrule
No LLM        & 10.3 & 4.69 \\
\hybridts{}             & 22.0 & 3.30 \\
Bayes-optimal           & --   & 3.02 \\
\bottomrule
\end{tabular}
\end{table}

\subsection{Belief-Update and Verbalized-Pipeline Controls}
\label{app:belief-controls}

\paragraph{Rule-based updates.}
We keep the LLM-elicited initial belief, the sampler, and the solver fixed and
replace the online LLM update with rule-based updates. Both tasks lose solve
rate without the LLM update (Table~\ref{tab:rule-update}).

\begin{table}[h]
\centering
\small
\caption{LLM-elicited prior followed by rule-based updates. Solved out of 40.}
\label{tab:rule-update}
\begin{tabular}{lcc}
\toprule
Task & Prior $+$ rule update & \Racer{} \\
\midrule
Wordle           & $\phantom{0}5.3_{\pm 0.6}$ & $22.0_{\pm 3.6}$ \\
Combination Lock & $27.0_{\pm 0.0}$ & $40.0_{\pm 0.0}$ \\
\bottomrule
\end{tabular}
\end{table}

\paragraph{Direct answering.}
In this baseline, the LLM selects questions and final guesses directly from the
full question--answer history, without a structured belief. \Racer{} solves
substantially more instances (Table~\ref{tab:direct}).

\begin{table}[h]
\centering
\small
\caption{Direct-answering baseline in 20 Questions. Solved out of 40.}
\label{tab:direct}
\begin{tabular}{lc}
\toprule
Method & Solved $\uparrow$ \\
\midrule
Direct answering & $11.3_{\pm 1.5}$ \\
\Racer{}         & $37.0_{\pm 0.0}$ \\
\bottomrule
\end{tabular}
\end{table}

\paragraph{\vanilla{} with the \Racer{} schema.}
We give \vanilla{} the schema of \Racer{}, keep its LLM sampler and planner, and
sweep its sampling temperature $\kappa$. No setting of $\kappa$ reaches \Racer{}
on any task (Table~\ref{tab:kappa}).

\begin{table}[h]
\centering
\small
\caption{\vanilla{} with the \Racer{} schema across sampling temperatures.
Solved out of 40.}
\label{tab:kappa}
\begin{tabular}{lcccc}
\toprule
Task & $\kappa{=}0.5$ & $\kappa{=}1$ & $\kappa{=}1.5$ & \Racer{} \\
\midrule
Wordle           & 15.3 & 17.0 & 14.7 & 22 \\
Combination Lock & 36.7 & 37.3 & 35.3 & 40 \\
20 Questions     & 18.0 & 19.0 & 17.3 & 37 \\
\bottomrule
\end{tabular}
\end{table}

\subsection{Automatically Designed Belief Schemas}
\label{app:auto-schema}

In the main experiments, the belief schema, realization mapping, and decision
rule of each task are specified manually, while validation, sampling, and belief
operations use shared routines. Here the LLM receives only the task description
and the four-operation interface contract, designs the belief schema from
scratch, and independently selects the same decision rules; JSON input/output and
numerical execution are unchanged. Automatic design performs comparably to manual
design across all five tasks (Table~\ref{tab:auto-schema}).

\begin{table}[h]
\centering
\small
\caption{Automatically designed versus manually specified belief schemas.}
\label{tab:auto-schema}
\begin{tabular}{lcc}
\toprule
Task & Auto & Manual \\
\midrule
Bernoulli regret $\downarrow$            & $2.74_{\pm 1.42}$ & $3.33_{\pm 1.78}$ \\
Combination Lock attempts $\downarrow$   & $3.13_{\pm 0.90}$ & $3.30_{\pm 0.91}$ \\
Wordle solved $\uparrow$                 & $23.7_{\pm 2.1}$  & $22.0_{\pm 3.6}$ \\
20 Questions solved $\uparrow$           & $37.7_{\pm 0.6}$  & $37.0_{\pm 0.0}$ \\
Customer service regret $\downarrow$     & $9.49_{\pm 9.61}$ & $9.37_{\pm 9.52}$ \\
\bottomrule
\end{tabular}
\end{table}

\subsection{Larger Environments and Tool Use}
\label{app:scaling}

\paragraph{RiverSwim without a reward hint.}
We extend RiverSwim to $S{=}4$ and $S{=}6$ states without a reward hint
($H{=}20$, $K{=}40$). \Racer{} attains lower regret than \vanilla{} at both sizes
(Table~\ref{tab:riverswim-large}).

\begin{table}[h]
\centering
\small
\caption{Larger RiverSwim without a reward hint. Cumulative regret, lower is
better.}
\label{tab:riverswim-large}
\begin{tabular}{lcc}
\toprule
Method & $S{=}4$ & $S{=}6$ \\
\midrule
\vanilla{} & 88.42 & 91.27 \\
\Racer{}   & 37.43 & 47.64 \\
\bottomrule
\end{tabular}
\end{table}

\paragraph{API-Bank.}
In API-Bank, the agent repeatedly chooses among APIs, learns their reliability
from feedback, and uses that belief to guide subsequent calls. \Racer{} attains
the lowest regret at every tool-space size, and \vanilla{} exceeds its context
limit at 30 and 50 APIs (Table~\ref{tab:apibank}).

\begin{table}[h]
\centering
\small
\caption{API-Bank tool selection. Cumulative regret, lower is better.}
\label{tab:apibank}
\begin{tabular}{lccc}
\toprule
APIs / rounds & Classical & \vanilla{} & \Racer{} \\
\midrule
20 / 100 & 22.83  & 16.28         & 10.03 \\
30 / 100 & 26.05  & context limit & 10.24 \\
50 / 500 & 110.43 & context limit & 57.88 \\
\bottomrule
\end{tabular}
\end{table}

\subsection{Belief Fidelity and Sensitivity}
\label{app:fidelity}

\paragraph{Belief fidelity.}
Table~\ref{tab:tv} reports the total-variation distance between the constructed
belief and the exact posterior in Combination Lock. The distance decreases over
episodes.

\begin{table}[h]
\centering
\small
\caption{Total-variation distance between the constructed belief and the exact
posterior in Combination Lock.}
\label{tab:tv}
\begin{tabular}{lcccccc}
\toprule
Episode & 0 & 1 & 2 & 3 & 4 & 5 \\
\midrule
TV & .972 & .605 & .188 & .157 & .125 & .104 \\
\bottomrule
\end{tabular}
\end{table}

\paragraph{Task descriptions.}
Arm identities are assigned at random and carry no signal; the arm descriptions
in the task description inform the elicited prior. With arm means and seeds
fixed, we remap the descriptions to the arms. Matched descriptions lower the
regret relative to the uniform prior (Table~\ref{tab:remap}).

\begin{table}[h]
\centering
\small
\caption{Bernoulli bandit ($T{=}100$) with remapped arm descriptions, in the
setting of \textsc{Inf}-TS in Table~\ref{tab:belief}. Cumulative regret, lower is
better.}
\label{tab:remap}
\begin{tabular}{lc}
\toprule
Prior & Regret \\
\midrule
Uniform               & 9.62 \\
LLM, matched          & 4.25 \\
LLM, scrambled        & 14.34 \\
LLM, reversed         & 27.15 \\
\bottomrule
\end{tabular}
\end{table}

\paragraph{Belief family.}
Modeling the RiverSwim rewards as Gaussian yields higher regret for \hybridts{}
than the reward family of the main setting (Table~\ref{tab:gaussian}).

\begin{table}[h]
\centering
\small
\caption{RiverSwim with a Gaussian reward family. Cumulative regret, lower is
better.}
\label{tab:gaussian}
\begin{tabular}{lc}
\toprule
Reward family & Regret \\
\midrule
Main setting & 9.51 \\
Gaussian     & 25.65 \\
\bottomrule
\end{tabular}
\end{table}

\end{document}